# From AI-ready to Agent-ready: Towards New Paradigm of Scientific Data Sharing in Agentic AI Era

**Yuanchun Zhou*** **Hengshu Zhu** **Hao Wang** **Qingqing Long**

Computer Network Information Center, Chinese Academy of Sciences, Beijing 100083, China

**Abstract** Next-generation artificial intelligence (AI) is evolving from LLM-based applications toward agentic AI systems with autonomous perception, planning, decision-making, and execution capabilities. Meanwhile, the service of scientific data sharing is shifting from “whether scientists can find and access data” to “whether they can use those data effectively to make new scientific discoveries”. Based on this background, the concept of AI-ready scientific data has emerged, aiming to address the key question of how AI models can use scientific data. In the agentic AI era, AI for Science (AI4S) applications further require scientific data to be autonomously discovered, understood, evaluated and traced by AI agents. This paper proposes the new concept of agent-ready scientific data and develops the PACT principles as its basic requirements. It further puts forward a new agent-ready scientific data sharing service design based on scientific data skill. Finally, this paper suggests that China should promote the formulation of standards for scientific data skills and the development of a global corresponding sharing platform, so as to build the scientific data infrastructure and governance system for open science in the agentic AI era.

**Keywords** scientific data, data sharing, agents, agent-ready, scientific data skill, open science, AI for Science

*** Corresponding author** Yuanchun Zhou · zyc@cnic.cn

## 1 New Challenges for Scientific Data Sharing in the Era of AI Agents

**Scientific data are fundamental to worldwide scientific discovery and national technological innovation.** Over the past two decades, the growth of open science, together with advances in data publishing and scientific data centers, has broadened the sharing of scientific data across institutional, disciplinary, and geographic boundaries. The UNESCO Recommendation on Open Science provides an international framework for advancing open science through infrastructure development, enabling policies, and collaboration among stakeholders[1]. As artificial intelligence (AI) becomes increasingly integrated into scientific research, AI-ready data have emerged as a key objective of scientific data governance. AI-ready data always require standardized format and explicit quality annotations that facilitate model training and inference[2].

**The rise of AI agents is reshaping how scientific data are accessed and used, as well as who interacts with data-sharing platforms.** This shift is reflected in recent national AI strategies. In May 2026, China issued guidelines recognizing agents as a key form of AI products and services, characterized by their capacity for autonomous perception, decision-making, interaction, and execution. Similarly, the UK’s AI Opportunities Action Plan highlights the emergence of agentic systems capable of pursuing specified goals through reasoning, planning, and action. In the scientific domain, AI Scientists[3] and agentic systems are already being explored for tasks rang-

ing from literature review to experimental design, data analysis, and result validation. As these capabilities advance, autonomous research agents are likely to become direct users of data-sharing platforms alongside human researchers. Such agents are able to select datasets, invoke tools, and orchestrate multi-step scientific workflows.

**Key challenges in scientific data sharing are evolving.** Traditional data sharing services are designed primarily for human users, aiming at making data easy to find and download. AI-ready data extend these requirements to support AI models and tools by ensuring that data are in standardized formats. Agent-ready data go a step further by enabling autonomous agents to discover, invoke, and combine data in an auditable manner. When performing scientific tasks, an agent must determine more than where a dataset is located. It must assess which scientific questions the dataset can help answer, whether its scale is appropriate for the task, what uncertainties it entails, and whether it can be meaningfully combined with other datasets. The agent must also determine whether its intended use of the data complies with applicable policies, whether the resulting analyses are reproducible, and whether responsibility for its actions can be traced. These requirements call for a new paradigm of scientific data sharing that goes beyond resource aggregation and format standardization. Agent-ready services transform scientific data from accessible resources into actionable capabilities for AI agents (Table1).

**Table 1. Comparison of three typical modes of scientific data sharing services**

| Mode | Main goal | Major users | Key characteristics | Main types of data resources | Limitations and challenges |
|---|---|---|---|---|---|
| **Human-ready** | Researchers can find and access the data. | Researchers | Data publication, search, download, citation and preservation. | Raw observational and experimental data, with their documentation. | People must understand and process the data one step at a time. The resources lack descriptions that researchers can quickly understand and callable procedures that software can invoke. |
| **AI-ready** | AI tools can read the data and models can use them. | Models and tools | Standardized format, tool-readable metadata, and quality control. | Raw data and labeled, structured data for model training and inference. | Services mainly support model training and data preparation. AI agents are unable to conduct autonomous tasks. |
| **Agent-ready** | AI agents can understand data-related tasks, invoke procedures and trace results. | AI agents | Task semantics, tool interfaces, callable workflows, dynamic composition and audit trails. | Resources linked to related tasks and tools, domain knowledge, descriptions, and execution interfaces. They also link to raw (human-ready) and AI-ready data. | Autonomous invocation, cross-domain composition, quality verification and trustworthy governance. |

# 2 PACT Principle and Scientific Data Skill

## 2.1 PACT Principle: Characteristics of Agent-Ready Data

“AI-ready” and “agent-ready” data emphasize different aspects. Dataset formats such as Croissant[4] aim to improve the portability and interoperability of datasets across AI tools and platforms, with an emphasis on the data themselves. “*Agent-ready*” data, by contrast, make domain knowledge and conditions of use explicit so that agents can determine how to use data for a given task at runtime. Furthermore, agent-ready resources can link to AI-ready data without modifying raw datasets. In this paradigm, agents are primarily responsible for interpreting research objectives, selecting appropriate computational methods, and validating results. AI-ready data cleaning remains the responsibility of established domain-specific models and experts.

Inspired by FAIR principles[2], we propose ***PACT***, a set of four principles that characterize agent-ready scientific data. Specifically, agent-ready scientific data should be purpose-aware, actionable, composable, and trustworthy. ***P (Purpose-aware)*:** Scientific data should describe both their content and their downstream uses. Scientific datasets should explicitly specify the scientific questions and typical tasks they can support, the conditions under which they are applicable, and the scenarios in which their use would be inappropriate. This enables agents to assess whether and how a dataset can be used for a given task and to recognize the limits of its applicability. ***A (Actionable)*:** Scientific data sharing should extend beyond static source files. Operations such as data cleaning, analysis, and validation should be encapsulated in scripts, workflows, and Model Context Protocol (MCP) services. Combined with execution environments provided by containers or sandboxes, these tools and services enable agents to directly invoke computational capabilities associated with the data. ***C (Composable)*:** Agents often need to integrate and analyze data across datasets and disciplines. Semantic dataset alignment should be established through domain ontologies, standardized vocabularies and entity identifiers. Datasets should explicitly describe variables, spatial and temporal scales, entity relationships, ontology mappings, and domain-specific constraints to support meaningful composition. ***T (Trustworthy)*:** The use of scientific data by agents should be supported by mechanisms that establish the credibility of evidence and enable accountability. These include quality control, uncertainty description, data provenance, and authorization records. Combined with integrity safeguards such as trusted timestamps and tamper-evident mechanisms, these measures support the reproducibility and verifiability of agent-driven scientific workflows and their findings, while ensuring that responsibility for individual actions can be traced.

## 2.2 Scientific Data Skill: Concept and Usage Mode

Agent *skills* are increasingly used to extend the capabilities of AI agents. Existing specifications generally define skills as reusable packages that combine workflows, contextual knowledge, and best practices and can be loaded on demand. However, their general-purpose design does not explicitly address the domain knowledge, quality requirements, and governance constraints associated with data usage. To bridge this gap, we introduce the **Scientific Data Skill (SciDSK)**, a data-centric unit of capability that binds a scientific dataset, a family of datasets, or a data source to its intended use cases, quality constraints, processing workflows, domain knowledge, and licensing terms.

The following example illustrates how data skills support a scientific task (Figure 1). An agent aims to assess changes in vegetation in a nature reserve over the past ten years and identify the climatic drivers of these changes, particularly water availability and temperature. The raw data required for this task are held separately by three data centers specializing in ecological observations, remote sensing, and meteorology, respectively. Each center registers a set of domain-validated scientific data skills on a shared platform. These skills include quality control and trend estimation for observational data, remote sensing image classification, and meteorological variable extraction. Upon receiving a research query from an agent, a platform composes the relevant skills based on the task semantics and required parameters, and then sends the requests to the relevant data centers. Each center performs the requested computations locally within an approved execution environment. Raw data remain within their respective institutional boundaries, and only authorized outputs are returned. The platform also records data versions, quality metrics, software environments, invocation timestamps, and authorization credentials, thereby establishing a verifiable chain of evidence. This shifts the unit of sharing from raw data files to callable skills.

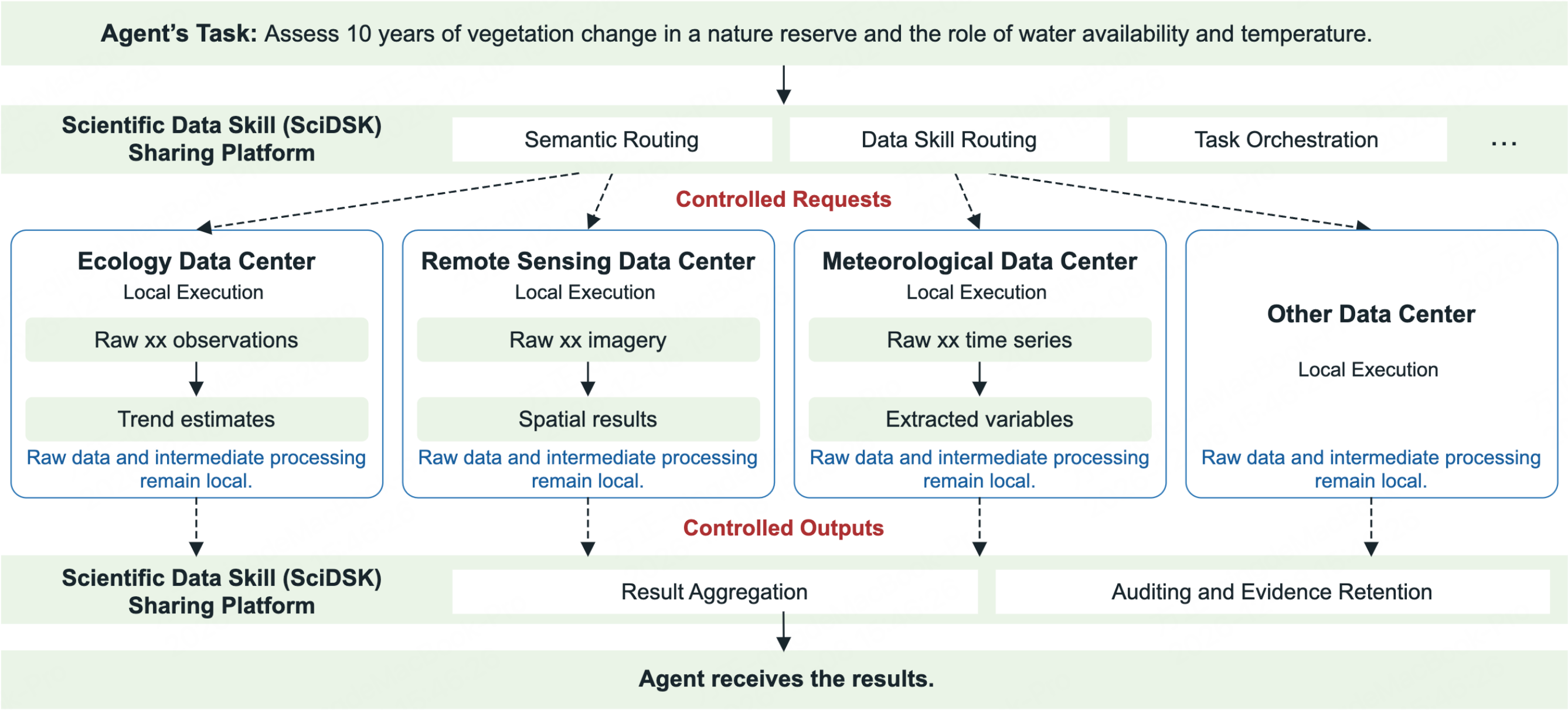

**Figure 1. Illustration of “agent-ready” scientific data sharing framework among multiple data centers**

Dashed lines denote controlled requests and outputs; raw data remain within their originating data centers.

## 3 A Platform for Sharing Scientific Data Skills: New Infrastructure for Open Science in the Agentic AI Era

### 3.1 Existing Scientific Data Infrastructures

Scientific data skills are more valuable when integrated into a broader ecosystem. In the era of AI agents, fostering such an ecosystem requires a shared platform for discovery and governance of data skills at scale. General-purpose platforms such as Zenodo and Dataverse enable researchers to share and cite datasets. Domain-specific services such as NCBI Datasets and NASA Earthdata provide access to life science and Earth science data, respectively, along with tools and resources for retrieval. In China, the Science Data Bank (ScienceDB) has also established a service across disciplines for data publication, persistent identification, and citation. While these infrastructures are fundamental to open science and AI-ready data, they primarily support the publication and preservation of scientific data. What is still lacking is a shared infrastructure that enables AI agents to properly invoke scientific data skills.

### 3.2 Key Strategies for Building the Platform

The designed scientific data skill (SciDSK) sharing platform would connect data producers, domain experts, data centers, agent developers, researchers, and publishers, etc. Together, they could transform dispersed scientific data resources into an evolving network of skills for data use. Skills would be registered globally. Domain experts would review them, and users could find them in one place. Open interfaces would provide trusted invocations for AI agents (Figure 2).

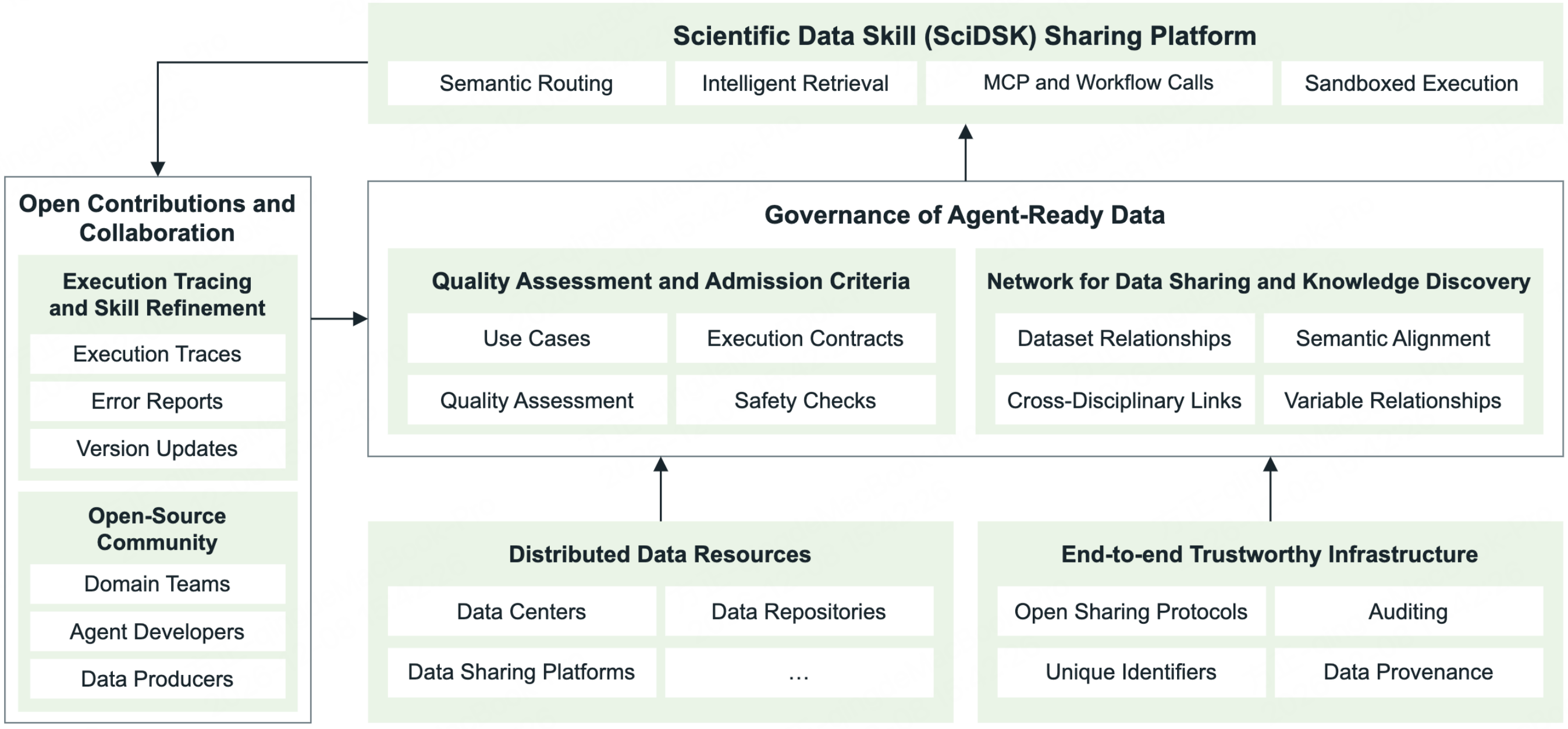

**Figure 2. Architecture of the scientific data skill (SciDSK) sharing platform in agentic AI era**

**1. Distributed data resources.** The platform should map existing data resources and package the services they support as skills that AI agents can invoke. It should also specify where these resources are held, who owns them, and what services each provider offers. Data centers would continue to collect and preserve data and provide services in their own fields. Each data skill exposes the operations available at the originating data center.

**2. End-to-end trustworthy infrastructure.** Scientific data sharing among AI agents requires infrastructure that ensures traceability and safety. Scientific data skills and their associated raw datasets should be assigned globally unique and citable identifiers, such as the Common Science and Technology Resource Identifier (CSTR) and the Digital Object Identifier (DOI). This would enable data skills to be cited and tracked in the same way as scientific papers. In addition, data skills should explicitly specify licensing terms, permissible uses, responsible parties, and security descriptions, thereby establishing safe agent-ready sharing policies. As data-sharing services increasingly involve interactions among multiple agents, ethical and security risks arise not only from individual access events but also from combinations of invocations across agents. Safeguards such as assessments of risks arising from combinations of data and operations, should therefore be introduced to prevent the propagation of errors in automated multi-agent environments.

**3. Data skill governance mechanisms.** The governance module has the following two components. To meet the admission criteria, each data skill should clearly define its intended tasks and execution contract and undergo both quality and safety assessments. Equally important is a network that supports data skill sharing and knowledge discovery across interconnected resources. The platform should align descriptions of variables and scales across registered skills so that agents can identify related datasets and combine compatible skills in a scientific workflow. For open data, the platform can support remote access and cloud-based analysis. For restricted or sensitive data, it should enforce access approval, support controlled computation, and ensure that outputs are de-identified and limited to the minimum necessary information.

**4. Agent-ready invocation and sharing services.** Based on the governance module, the platform should provide AI agents with four basic capabilities: semantic routing, intelligent retrieval, workflow invocation, and sandboxed execution. Semantic routing translates scientific queries into actionable data requirements and combinations of data skills. Intelligent retrieval identifies suitable skills based on the requested domain, data modality and licensing constraints, etc. Workflow invocation enables agents to access and invoke data services. Sandboxed execution provides an isolated environment for validating executable scripts and generated outputs.

**5. Promote open sharing and collaboration across the ecosystem.** The long-term sustainability of a data skill-sharing platform relies on an open community and diverse participants. The platform should invite domain teams, agent developers, and data producers to collaboratively develop scientific data skills. It should also leverage execution traces and error reports to enable the evolution of skills, continuously refining high-quality data skills while identifying underperforming ones for revision or removal.

## 4 Policy Recommendations

The success of AI agents presents China with a strategic opportunity to shape the future of global scientific data sharing. By leveraging its scientific data centers and experience, China should take the initiative in developing an approach for agent-ready scientific data that can inform the evolution of global open science practices.

**1. Help develop international standards for agent-ready scientific data and propose China’s approach.** Government agencies, national data centers and platforms, universities, and research institutes should jointly develop a common specification for scientific data skills. It should define what qualifies as a data skill and how to describe the tasks it supports. It should also cover interface contracts, runtime environments, licenses, citation rules, security levels, and audit requirements. China should actively participate in international efforts to develop open science standards through organizations such as the Committee on Data of the International Science Council (CODATA) and the International Organization for Standardization (ISO).

**2. Conduct large-scale pilots in areas where China has strengths.** Initial efforts should target fields such as materials science, space science, and environmental science, prioritizing high-quality, openly accessible datasets with substantial usage and citation impact. Developing scientific data skills at scale requires sustained participation from research teams. A collaborative community can help integrate domain expertise, data quality assessments, and task-specific applicability constraints throughout the skill development process.

**3. Build a global platform for sharing scientific data skills for open science infrastructure.** China should leverage existing data centers to establish a global platform for sharing data skills. The platform should support skill registration, routing, validation, invocation, version management, and security auditing. It should cooperate with international platforms such as Zenodo and Dataverse. For restricted or sensitive data, controlled and privacy-preserving computation could keep data at the originating center while allowing agents to invoke approved requests and obtain auditable results.

**4. Recognize contributions to scientific data skills and strengthen policies to encourage participation.** High-quality data skills should be considered in assessments of research projects and contributions to open science. Contributors need clear rules on authorship and citation, credit for work on each version, and responsibility for maintenance. Users need procedures for citing skills, complying with licenses, and reporting back on derived outputs. Security and trust should be basic needs for both standards and platforms. Data and skills should be managed by category and risk level, with explicit permissions, static scanning, sandbox validation, call logs, and records of who is accountable. Access should be as open as possible, with restrictions only where necessary[1].

## 5 Conclusion

AI agents are reshaping scientific data sharing by shifting the focus from data access to data use capabilities. As AI4S advances, China should prioritize the development of agent-ready scientific data, formalize reusable data capabilities as scientific data skills, and build a global platform for sharing these skills. By coordinating efforts in standards development, platform construction, and pilot initiatives, China could translate its wealth of scientific data into strategic strengths in shaping the norms of open science, and fostering an ecosystem for capacity building in the era of AI agents. In doing so, China could offer forward-looking insights and approaches to advancing scientific innovations worldwide.

## Funding

This work was supported by the National Natural Science Foundation of China (No. 92470204) and the Strategic Priority Research Program of the Chinese Academy of Sciences (No. XDB1350100).

## About the corresponding author

Yuanchun Zhou is a professor at the Computer Network Information Center, Chinese Academy of Sciences, where he serves as director and chairs the Academic Committee. His research focuses on scientific data and data intelligence.